\documentclass[10pt,twocolumn,letterpaper]{article}
\usepackage[pagenumbers]{cvpr}

\usepackage{amsthm}

\newtheorem{proposition}{Proposition}
\newtheorem{theorem}{Theorem}
\newtheorem{corollary}{Corollary}
\definecolor{cvprblue}{rgb}{0.21,0.49,0.74}
\usepackage[breaklinks,colorlinks,allcolors=cvprblue]{hyperref}
\title{Ebb: Event-Level Token Budgets for Streaming Video LLMs}
\newcommand{\EbbAuthorNames}{MengFei Gu\textsuperscript{1}\quad Moxu Duan\textsuperscript{1}\quad Yuwang Wang\textsuperscript{2,\ensuremath{\dagger}}\quad Jingwen Fu\textsuperscript{3,\ensuremath{\dagger}}}
\newcommand{\EbbAffiliations}{%
  {\normalsize\textsuperscript{1}Beijing Jiaotong University\quad\textsuperscript{2}Tsinghua University}\\[-1pt]
  {\normalsize\textsuperscript{3}Beijing Zhongguancun Academy}}
\newcommand{\EbbPDFAuthors}{MengFei Gu; Moxu Duan; Yuwang Wang; Jingwen Fu}
\newcommand{\EbbCodeURL}{}
\newcommand{\EbbContact}{}
\newcommand{\EbbCodeLine}{%
  \ifdefempty{\EbbCodeURL}{}{\\[3pt]{\normalsize\textbf{Code:} \href{\EbbCodeURL}{\expandafter\nolinkurl\expandafter{\EbbCodeURL}}}}}
\newcommand{\EbbContactLine}{%
  \ifdefempty{\EbbContact}{}{\\[2pt]{\normalsize\EbbContact}}}

\author{\EbbAuthorNames\\[3pt]\EbbAffiliations\EbbContactLine\EbbCodeLine}
\hypersetup{pdftitle={Ebb: Event-Level Token Budgets for Streaming Video LLMs},pdfauthor={\EbbPDFAuthors},pdfsubject={Preprint}}
\makeatletter
\g@addto@macro\@thanks{\footnotetext[2]{Corresponding authors.}}
\makeatother
\AtBeginDocument{%
  \crefname{figure}{Fig.}{Figs.}%
  \crefname{table}{Table}{Tables}%
  \crefalias{subtable}{table}%
  \crefname{equation}{Eq.}{Eqs.}%
  \crefname{proposition}{Proposition}{Propositions}%
  \crefname{theorem}{Theorem}{Theorems}%
  \crefname{corollary}{Corollary}{Corollaries}%
}
\makeatletter

\apptocmd{\@maketitle}{%
  \par\begingroup
  \renewenvironment{figure*}[1][]{\begin{minipage}{\textwidth}\captionsetup{type=figure,hypcap=false}}{\end{minipage}}%
  \begin{figure*}[t]
\centering
\includegraphics[width=\linewidth]{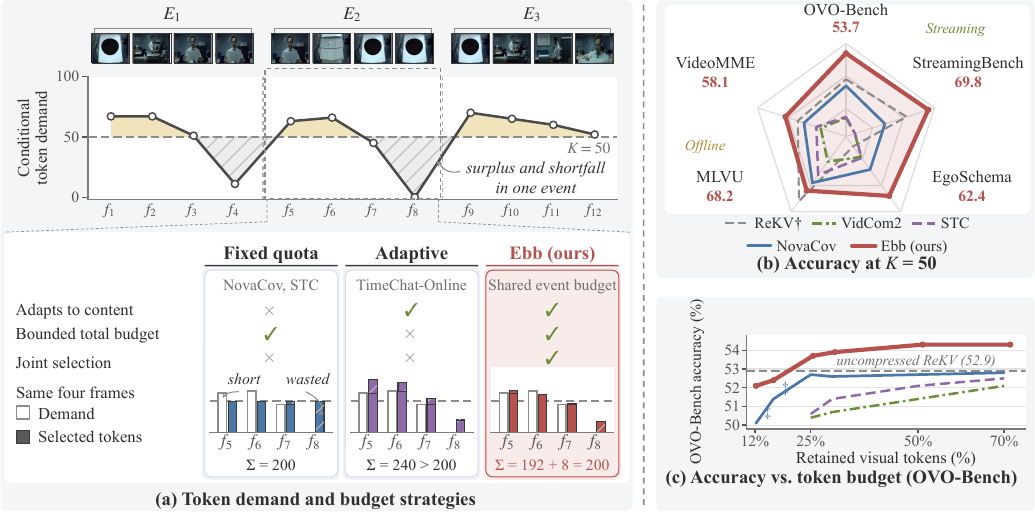}
\caption{\textbf{Per-frame budgets misallocate tokens within events.} (a) Conditional token demand in an OVO-Bench stream under a quota of $K = 50$: surplus (gray) and shortfall (yellow) occur within the same event. A fixed quota ignores demand, an adaptive per-frame budget leaves the total unbounded, and Ebb shares one budget across the event. (b) Accuracy at $K = 50$; each axis is scaled independently. (c) Accuracy on OVO-Bench versus the ratio of retained visual tokens; baselines use ReKV retrieval. $^\ddagger$ NovaCov below 25\% uses our reimplementation.}
\label{fig:teaser}
\end{figure*}
  \par\endgroup\vspace{8pt}%
}{}{\PackageError{Ebb}{Cannot place teaser}{}}
\makeatother
\begin{document}
\maketitle
\begin{abstract}
Visual token compression for streaming video LLMs operates causally, before the question is known. Existing methods decide how many tokens each frame keeps when the frame arrives. We show that this per-frame budget assumption misallocates tokens: under a feature-coverage measure of conditional token demand, frames that receive more tokens than they need and frames that receive fewer frequently coexist within the same event. Sharing a budget within an event seems to conflict with streaming, because a question may arrive before the event ends, but streaming only requires the model to be answerable at any moment, not every frame to be finalized on arrival. Building on this, we propose Ebb, a training-free, query-agnostic method that makes the event the unit of budgeting, finalization, and memory. Event residual selection lets the frames of an event compete for one budget, and a revisable tail keeps the unfinished event ready for answering. Keeping about 25\% of the visual tokens, Ebb reaches 53.7 on OVO-Bench and 69.8 on StreamingBench, 1.0 and 1.4 points above the strongest prior method, with gains on three offline benchmarks and a second backbone, and its revisable tail lowers the time to first token to 288 ms, below that of per-frame methods.
\end{abstract}

\section{Introduction}
\label{sec:introduction}

Streaming video understanding asks a video large language model (Video-LLM) to follow a video as it unfolds and to answer questions at any moment \cite{ReKV,StreamingBench,OVOBench}. Every frame adds hundreds of visual tokens: at 0.5 fps and 196 tokens per frame, one hour of video yields about 350K tokens, and the prefill cost and the KV cache grow with the stream. Training-free methods therefore compress visual tokens causally and without the question before they reach the language model \cite{StreamingTOM,NovaCov,STC}. They have steadily improved \emph{which} tokens to keep, from scoring tokens by saliency or inter-frame difference \cite{STC,StreamingTOM} to selecting sets by their marginal gain \cite{NovaCov} and adaptively dropping tokens that resemble the previous frame \cite{TimeChatOnline,FluxMem}.

\begin{figure}[t]
\centering
\includegraphics[width=\linewidth]{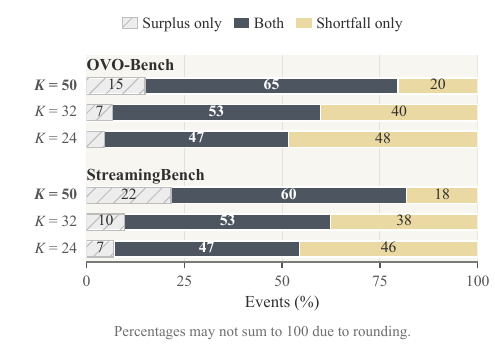}
\caption{\textbf{Surplus and shortfall coexist within events.} Share of events that contain only surplus frames, both kinds, or only shortfall frames under a per-frame quota $K$, with demand measured at $\epsilon = 0.10$. Results for other tolerances are in Appendix~G.}
\label{fig:coexist}
\end{figure}

However, these methods agree on \emph{how many} tokens a frame may keep: the number is settled when the frame arrives, either by a fixed quota or by a threshold on adjacent frames. We call this shared premise the \textbf{per-frame budget assumption}. Yet how many tokens a frame needs depends on what the model has already received. We measure this with a feature-coverage proxy, the \textbf{conditional token demand} of a frame: the number of tokens a fixed greedy coverage rule needs to bring the mean cosine residual of the frame below a tolerance $\epsilon$, given the earlier frames of the same event; the measure is independent of Ebb's objective (Appendix~G). With $\epsilon = 0.10$, frames on OVO-Bench demand 36.6 tokens on average, well below a quota of 50, yet 37\% of them demand more than 50, and 65\% of events on OVO-Bench and 60\% on StreamingBench contain both surplus and shortfall frames (\cref{fig:teaser}a and \cref{fig:coexist}; the share depends on $\epsilon$, Appendix~G). The per-frame budget thus has slack on average but still leaves individual frames short.

From the perspective of allocation, the per-frame budget assumption has two limitations. First, the budget of a frame is fixed from its own or adjacent statistics before the rest of the event is seen, so tokens cannot move from frames whose content is already covered to frames where an action begins or a small object appears. Second, tokens of different frames never compete, so even well-chosen per-frame counts cannot account for how tokens complement one another across frames: allocating quotas by novelty at the same total recovers only half of the gain of joint selection (\cref{tab:budget-unit}).

A natural remedy is to share the budget within an event. This appears to conflict with streaming, because comparing frames requires waiting for the event to end, whereas a question may arrive at any moment; we call this the \textbf{deadline dilemma}. Our key observation is that streaming requires the model to be \emph{answerable} at any moment, not every frame to be \emph{finalized} on arrival. Building on it, we propose \textbf{Ebb}, a training-free, query-agnostic method that makes the event the unit of budgeting, finalization, and memory. \emph{Event residual selection} first summarizes the shared scene with a few Global tokens and then lets the tokens of all frames in the event compete for the remaining budget, keeping at each step the token that most reduces the unexplained part of the event's features and their spatio-temporal changes; per-frame counts emerge from the selection (\cref{fig:teaser}a, bottom). The \emph{revisable tail} re-selects and prefills the unfinished event between frames, so a complete context is ready before any question arrives.

\begin{figure*}[t]
\centering
\includegraphics[width=\linewidth]{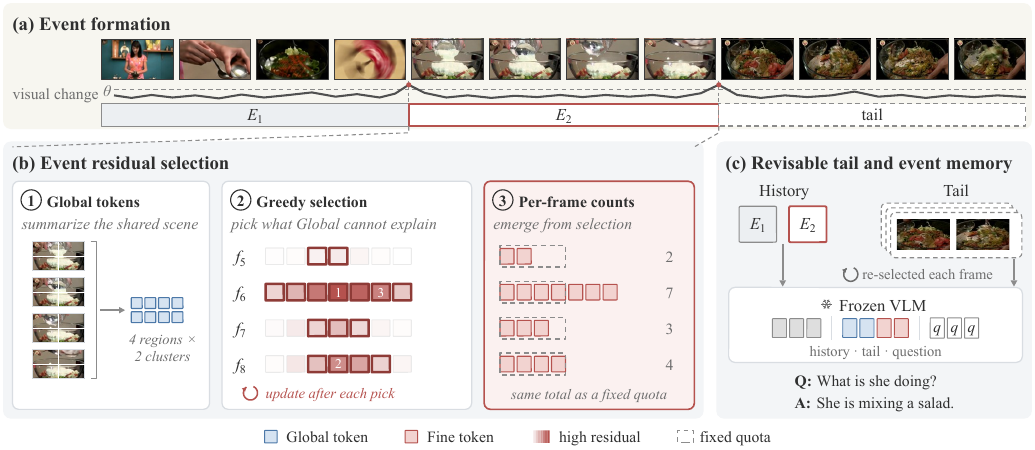}
\caption{\textbf{Overview of Ebb.} (a) Frames are grouped online into causal events. (b) Within an event, Global tokens summarize the shared scene, and Fine tokens are selected from all frames under one budget. (c) Finished events are committed to the history; the tail is re-selected as each frame arrives, and questions are answered from both.}
\label{fig:method}
\end{figure*}

With about 25\% of the visual tokens retained, Ebb achieves the best accuracy among training-free compression methods on two streaming and three offline benchmarks (\cref{fig:teaser}b). It reaches 53.7 on OVO-Bench and 69.8 on StreamingBench, 1.0 and 1.4 points above NovaCov \cite{NovaCov}, exceeds uncompressed ReKV once 25\% of the tokens are kept, and widens its margin over NovaCov to 2.0 points at 12\% (\cref{fig:teaser}c). Event-level budgets also call for event-level memory: Ebb leads NovaCov under every memory readout, most clearly when recent complete events are read by time (\cref{tab:memory}). The revisable tail reduces the time to first token from 352 ms to 288 ms without changing the answers (\cref{tab:efficiency}).

The contributions of this work can be summarized as follows:

\begin{itemize}
\item We identify the per-frame budget assumption shared by streaming token compression methods and, with a feature-coverage measure of conditional token demand, show that it leaves surplus and shortfall frames side by side within events.
\item We show that streaming requires answerability rather than immediate finalization, and propose Ebb, which makes the event the unit of budgeting, finalization, and memory; its selection score equals the residual energy removed at each step, which yields a greedy guarantee and error bounds.
\item Ebb achieves the best accuracy among training-free compression methods on two streaming and three offline benchmarks and on LLaVA-Video-7B, and ablations trace the gain to sharing the budget within events.
\end{itemize}

\section{Related Work}
\label{sec:related-work}

\paragraph{Streaming video understanding.} Streaming video models answer questions over causal video prefixes \cite{StreamingBench,OVOBench}; dedicated models also learn when to respond \cite{VideoLLMOnline,Dispider}. Training-free adaptations of offline Video-LLMs cache frames' KV and retrieve relevant history (ReKV \cite{ReKV}) or compress or evict KV by query-agnostic criteria when the cache exceeds its budget (LiveVLM, StreamMem, InfiniPot-V \cite{LiveVLM,StreamMem,InfiniPotV}). These methods prefill every frame in full; Ebb instead compresses tokens before the language model and is complementary to them.

\paragraph{Visual token compression for Video-LLMs.} Training-free token compression reduces the cost of Video-LLMs by merging similar tokens \cite{ToMe}, keeping tokens that receive high attention \cite{VisionZip,FastV}, or exploiting redundancy at both the frame and token levels \cite{VidCom2}. LongVU combines temporal and spatial compression for long-video understanding \cite{LongVU}. Several offline methods first divide the video into temporally coherent segments and compress within each segment \cite{holitom,fastvid}. Because the whole video is visible, every segment is complete when it is compressed. In streaming, the current event is still unfinished when a question arrives, which is exactly the deadline dilemma that Ebb addresses. Streaming methods additionally operate causally. STC scores tokens with spatial and temporal anchors and reuses vision encoder computation across similar frames \cite{STC}. StreamingTOM selects tokens by adjacent-frame change and saliency under a fixed per-frame budget \cite{StreamingTOM}. NovaCov formulates compression as set selection and measures novelty against a bounded historical reference bank \cite{NovaCov}. TimeChat-Online and FluxMem adapt how many tokens each frame drops according to adjacent-frame difference or scene statistics; the former requires training \cite{TimeChatOnline,FluxMem}. Such budgets are adaptive, but they are still decided per frame, from the frame's own or adjacent statistics, at the moment it arrives. Ebb keeps the causal, query-agnostic setting but lets all frames of an event compete in one selection, so that per-frame counts follow from what the other frames already provide.

\paragraph{Greedy subset selection.} Choosing a few observations that best reconstruct a signal is a classical problem in sparse approximation and kernel interpolation. Forward regression enjoys approximation guarantees expressed through the submodularity ratio \cite{DasKempe2011}, and f/P-greedy selects interpolation points by the ratio of residual to power function \cite{Wenzel2023}. Under a graph-based feature model, event residual selection reduces to these procedures, which gives its selection score an exact meaning and its greedy solution a guarantee (\cref{sec:theory}).

\section{Method}
\label{sec:method}

\subsection{Overview}
\label{sec:overview}

Ebb treats the event as the unit of budgeting, finalization, and memory (\cref{fig:method}). Frames arrive one by one and are passed through a frozen vision encoder. An online boundary detector groups consecutive frames into bounded causal events (\cref{fig:method}a). For each event, event residual selection (\cref{sec:selection}) spends a budget shared by all of its frames: it first builds a few Global tokens that summarize the scene, and then selects Fine tokens, which are original patch tokens, from all frames jointly, so that the number of tokens per frame is an outcome rather than an input (\cref{fig:method}b). Ebb keeps two kinds of context (\cref{fig:method}c). Finished events are compressed once, prefilled, and committed to the history. The event still in progress forms the tail, which is re-selected and prefilled in the background every time a new frame arrives (\cref{sec:tail-memory}). When a question arrives, the language model reads the most recent complete events from the history together with the current tail, both already in its KV cache, so answering only requires prefilling the question and decoding.

\subsection{Problem Formulation}
\label{sec:formulation}

\paragraph{Streaming inference.} We follow the setting of ReKV \cite{ReKV}. Frames arrive as a stream, and the vision encoder maps frame $t$ to $N$ visual tokens indexed by $\mathcal{I}_t$ ($N = 196$ on a $14\times 14$ grid for LLaVA-OneVision). Compression is causal and query-agnostic: it may use only the frames that have arrived and never the question. The retained tokens are prefilled into the KV cache of the language model and serve questions asked at any later time.

\paragraph{Per-frame budgets.} Existing methods select, when frame $t$ arrives,

\begin{equation}\label{eq:frame-budget}
S_t \in \arg\min_{S \subseteq \mathcal{I}_t,\ |S| = K_t} J_t(S),
\end{equation}

where $J_t$ is a method-specific loss (e.g., a negative saliency or coverage score) and $K_t$ is fixed on arrival: $K_t = K$ for fixed quotas, or $K_t$ is set from the frame's own statistics for threshold-based methods. \cref{eq:frame-budget} formalizes the per-frame budget assumption.

\paragraph{Event budgets.} We segment the stream online into causal events $e$ of at most 16 frames, opening a new event according to a causal HLS color-descriptor rule with threshold $\theta$ (Appendix~B). The descriptor is computed on raw frames, so segmentation is cheap and independent of the backbone, and the 16-frame cap bounds the cost of the tail (\cref{sec:tail-memory}). The budget is shared within each event:

\begin{equation}\label{eq:event-budget}
S_e \in \arg\min_{S \subseteq \mathcal{I}_e,\ |S| \le B_e} J_e(S), \qquad B_e = K\,|e|,
\end{equation}

where $B_e$ counts both Global and Fine tokens, so the average budget per frame equals that of a fixed quota $K$. Any selection that is feasible under per-frame quotas is also feasible under \cref{eq:event-budget} (\cref{prop:feasible}). \cref{eq:event-budget} leaves two choices open: the loss $J_e$, which needs to make tokens from different frames comparable (\cref{sec:selection}), and how to stay answerable before $e$ ends (\cref{sec:tail-memory}).

\subsection{Event Residual Selection}
\label{sec:selection}

\paragraph{Global and Fine tokens.} Stack all tokens of an event as $X \in \mathbb{R}^{n\times D}$ with $n = |e|N$. The language model receives two kinds of tokens from an event. Global tokens summarize the shared scene: each frame's grid is divided into $2\times 2$ regions and averaged within each region; within each region, the frames of the event are grouped into two clusters by similarity, so that an event whose content changes within a region, such as a hand entering, keeps both states in its Global tokens. Each cluster is averaged with weights dominated by its representative frame (Appendix~A). This yields $M_e = 8$ Global tokens per event (4 for single-frame events). Given the clustering, pooling is linear, $G = AX$, and every position belongs to exactly one pooling group, recorded by an indicator matrix $P$ with $AP = I$. Fine tokens are a subset $X_S$ of the original tokens that fills the remaining $k_e = B_e - M_e$ slots.

\paragraph{Minimum-energy completion.} To compare tokens across frames, we ask how well the received tokens explain the whole event. We build a spatio-temporal graph within the event: temporal edges connect the same position in adjacent frames, and spatial edges connect adjacent positions within the same region of a frame. With graph Laplacians $L_t$ and $L_s$, define

\begin{equation}\label{eq:energy-norm}
H = I + L_t + \gamma L_s, \qquad \|Y\|_H^2 = \operatorname{tr}\!\left(Y^\top H Y\right),
\end{equation}

with $\gamma = 0.25$. The norm $\|\cdot\|_H$ measures a token itself, its change across adjacent frames, and its spatial structure. Reconstruction proceeds in two steps. The Global tokens first give a base $\bar X = PG$ that describes each position by the Global token it belongs to; since $AP = I$, $A\bar X = G$. The selected Fine tokens then correct this base:

\begin{equation}\label{eq:completion}
\begin{aligned}
\hat X_S &= \bar X + \hat Z_S,\\
\hat Z_S &= \arg\min_{Z} \|Z\|_H^2 \\ &\text{s.t.}\ \ AZ = 0,\ \ Z[S] = X[S] - \bar X[S].
\end{aligned}
\end{equation}

Among all corrections that leave the Global tokens unchanged and agree with the selected Fine tokens, \cref{eq:completion} takes the smoothest one in space and time. Unselected positions thus start from their Global base and are corrected through the graph by nearby selected tokens. Using the Global tokens as the base also guarantees a sanity property: if all features in an event are identical, $\bar X = X$ even under unequal pooling weights, so no spurious residual arises.

\paragraph{Event residual energy.} The loss of Ebb is the energy of the reconstruction residual,

\begin{equation}\label{eq:residual}
E(S) = \|R_S\|_H^2, \qquad R_S = X - \hat X_S,
\end{equation}

i.e., we instantiate $J_e = E$ in \cref{eq:event-budget}. A token contributes nothing to $E$ only if it, together with its differences from adjacent frames and positions, can be reconstructed from what the model receives. The temporal term makes $E$ sensitive to change, which streaming questions ask about most often. Because the Global tokens are themselves fed to the language model, static content is explained before selection starts, and the Fine budget goes to actions, small objects, and state changes that the Global tokens cannot express. Unlike a proxy reference bank that serves only selection \cite{NovaCov}, the reference of $E$ is exactly what the language model receives.

\paragraph{Joint greedy selection.} We minimize $E(S)$ greedily. Starting from the Global-only state, each step selects, among the candidates from all frames of the event,

\begin{equation}\label{eq:greedy}
j^\star = \arg\max_{j \notin S} s(j \mid S), \qquad s(j \mid S) = \frac{\|R_S[j]\|_2^2}{\Sigma_S[j,j]},
\end{equation}

where $\Sigma_S$ is the conditional covariance given the Global tokens and $S$ (with $\Sigma = H^{-1}$; explicit form in Appendix~B). $\Sigma_S[j,j]$ measures how much token $j$ can still vary given the current observations, so the score favors tokens that are both poorly reconstructed and not yet pinned down by their neighbors. Each step needs only a rank-one residual and conditional covariance update (Appendix~B). The four regional subgraphs are disconnected, so selection changes scores only within its region, while all regions compete for the same budget. The per-frame Fine count, $|S \cap \mathcal{I}_t|$, is never specified; frames explained by the Global tokens are rarely selected, whereas rapidly changing frames keep receiving tokens (\cref{fig:qualitative}).

\subsection{Revisable Tail and Event Memory}
\label{sec:tail-memory}

\paragraph{Tail.} When a question arrives, the current event has usually not ended; we call its arrived prefix the tail. Because the clustering of an unfinished event is not yet determined, each tail frame uses its four regional means as Global tokens, and the remaining $46n$ slots (for $n$ tail frames) are filled by the selection of \cref{sec:selection}, run jointly over all tail frames. Whenever a new frame arrives, Ebb re-selects the extended prefix and prefills it during the idle time between frames, publishing a ready-to-use context when the update completes. The tail always occupies the positions right after the last committed event; each revision discards the previous tail KV and prefills the new one from that position, so the committed history is never recomputed (Appendix~C). The background cost per frame is bounded by one prefix selection and a prefill of at most $16 \times 50 = 800$ tokens. When the event ends, Ebb re-selects over the complete event with event-level Global tokens and commits the result to the history; the temporary tail results are discarded.

\paragraph{Event memory.} Ebb builds on ReKV but reads the history by time instead of retrieving it by the question: at answering time, it reads complete events backward from the most recently committed one, and the history and the tail together hold at most 3,200 visual tokens. The unit of reading matches the unit of selection. The Fine tokens of an event are chosen jointly, each covering what the Global tokens and the other selected tokens leave unexplained, so they are informative as a set; reading an event only in part discards this complementarity. Tokens selected frame by frame have no such dependence, so reading the most recent complete events brings little to per-frame methods (\cref{tab:memory}). The readout covers about 64 frames, roughly two minutes at 0.5 fps, and is ready before the question arrives; for questions about earlier content, Ebb can instead retrieve complete events by the question (\cref{tab:memory}). For offline evaluation, Ebb retrieves question-relevant complete events (\cref{sec:setup}); compression remains query-agnostic in both settings.

\paragraph{Invariance.} Prepared and JIT contexts coincide in exact arithmetic for identical payloads and positional state. The recorded OVO pair differs on one of 3,035 answers (\cref{sec:efficiency}). Appendix~C documents the payload difference, versioning, and overhead.

\subsection{Theoretical Properties}
\label{sec:theory}

Proofs are in Appendix~D.

\begin{proposition}[Feasible-set inclusion]
\label{prop:feasible}
Under the same average budget and the same Global tokens, every selection that is feasible under per-frame quotas is feasible under the event budget. Hence, for any loss, the optimum under the event budget is no worse than that under per-frame quotas.
\end{proposition}

\begin{proposition}[Exact energy reduction]
\label{prop:energy}
For any $S$ and $j \notin S$, $E(S) - E(S \cup \{j\}) = s(j \mid S)$.
\end{proposition}

Each step thus removes the most residual energy available, and the final energy equals the initial energy minus the sum of the scores of all steps. \cref{prop:energy} also yields an error bound for any linear readout of the features, such as a single token or the change of a position between two moments, which tightens monotonically as the budget grows (Appendix~D).

\begin{theorem}[Approximation guarantee]
\label{thm:guarantee}
Let $\Phi(S) = E(\emptyset) - E(S)$, and let $S^g$ be the $k_e$ tokens selected by the greedy rule. Then
\begin{equation}\label{eq:guarantee}
\Phi(S^g) \ \ge\ \left(1 - e^{-\eta}\right)\max_{|S| = k_e} \Phi(S),
\end{equation}
\end{theorem}

where $\eta$ is the submodularity ratio of $\Phi$ \cite{DasKempe2011}. Combined with \cref{prop:feasible}, the same bound holds against the optimum under per-frame quotas.

\begin{corollary}[Single-step cost of per-frame quotas]
\label{cor:quota}
Let $g_t(S) = \max_{j \in \mathcal{I}_t \setminus S} s(j \mid S)$ be the largest energy reduction obtainable by adding one token to frame $t$. If a per-frame quota forces the next token into frame $a$ while the quota of frame $b$ is exhausted, this step reduces the energy by at least $g_b(S) - g_a(S)$ less than assigning the token to frame $b$ in the same state.
\end{corollary}

A frame with $g_a$ close to zero is in surplus: its quota forces it to keep tokens that barely reduce the energy. A frame whose $g_b$ remains large when its quota runs out is in shortfall. Event residual selection presets no per-frame counts, so every token goes to the frame with the largest $g_t$ at that moment; \cref{fig:qualitative} shows the resulting allocation on real streams.

\section{Experiments}
\label{sec:experiments}

\subsection{Experimental Setup}
\label{sec:setup}

\paragraph{Benchmarks.} For streaming video understanding, we use OVO-Bench \cite{OVOBench} and StreamingBench \cite{StreamingBench} on NovaCov's evaluation sets (644 videos and 3,035 questions; 498 videos and 2,495 questions), following the official protocols. For offline long video understanding, we use EgoSchema \cite{EgoSchema} (full 5,031-question test set, official server), MLVU-dev \cite{MLVU}, and VideoMME \cite{VideoMME} without subtitles.

\paragraph{Implementation details.} All methods use LLaVA-OV-7B in ReKV at 0.5 fps \cite{LLaVAOneVision,ReKV}, replacing only pre-LLM token selection. Each frame yields $N = 196$ visual tokens; we retain $K = 50$ on average (about 25\%), including Ebb's Global tokens. Events have at most 16 frames, $\theta = 0.1633219831372945$, and $\gamma = 0.25$. Ebb reads recent complete events for streaming and question-relevant complete events offline (\cref{sec:tail-memory}). Hyperparameters are fixed across benchmarks and budgets. We use an NVIDIA GeForce RTX 5090 GPU (32 GB), FP16, and greedy decoding.

\paragraph{Baselines.} We compare with ToMe~\cite{ToMe}, VisionZip~\cite{VisionZip}, VidCom2~\cite{VidCom2}, STC~\cite{STC}, StreamingTOM~\cite{StreamingTOM}, and NovaCov~\cite{NovaCov}, with uncompressed ReKV as a reference ($^\dagger$). StreamingTOM uses only its compression module, so that all methods share the ReKV memory and differ only in token selection, and is run under our protocol ($^*$); the other baselines in \cref{tab:main} are taken from NovaCov~\cite{NovaCov}, whose ReKV and STC numbers we reproduce. Controlled comparisons use our reimplementation of NovaCov ($^\ddagger$; 52.5 vs.\ 52.7 reported on OVO-Bench, Appendix~F).

\subsection{Main Results}
\label{sec:main-results}

\begin{table*}[t]
\centering
\caption{\textbf{Main results at $K = 50$ with LLaVA-OV-7B.} RT, BW, and FW are the Real-Time, Backward, and Forward groups of OVO-Bench; Avg. is the mean of the five Overall scores. Bold: best among compressed methods. $^\dagger$ uncompressed; * run by us; other baselines from NovaCov~\cite{NovaCov}. Ebb reads complete events and the other rows use ReKV retrieval (see \cref{tab:memory}).}
\label{tab:main}
\small
\setlength{\tabcolsep}{4pt}
\fontsize{8}{9.5}\selectfont
\setlength{\tabcolsep}{3pt}
\definecolor{ebbrowblue}{HTML}{EAF2F8}
\definecolor{ebbrowgray}{HTML}{EFEFEF}
\begin{tabular*}{\textwidth}{@{\extracolsep{\fill}}lccccccccc@{}}
\toprule
Method & \shortstack{OVO\\RT} & \shortstack{OVO\\BW} & \shortstack{OVO\\FW} & \shortstack{OVO\\Overall} & StreamingBench & EgoSchema & MLVU & VideoMME & Avg. \\
\midrule
\noalign{\begingroup\color{ebbrowgray}\hrule height 9.5pt\endgroup\vskip -9.5pt}
ReKV (Full)$^\dagger$~\cite{ReKV} & 64.4 & 46.7 & 47.8 & 52.9 & 69.1 & 57.7 & 68.6 & 57.7 & 61.2 \\
ToMe~\cite{ToMe} & 53.1 & 42.9 & 43.3 & 46.4 & 59.4 & 55.2 & 63.1 & 51.7 & 55.2 \\
VisionZip~\cite{VisionZip} & 53.8 & 44.0 & 44.7 & 47.5 & 60.4 & 55.8 & 63.2 & 51.6 & 55.7 \\
VidCom2~\cite{VidCom2} & 60.4 & 45.6 & 45.2 & 50.4 & 63.6 & 60.6 & 67.1 & 56.8 & 59.7 \\
STC~\cite{STC} & 60.5 & 45.5 & 45.8 & 50.6 & 63.7 & 60.8 & 67.6 & 57.1 & 60.0 \\
StreamingTOM*~\cite{StreamingTOM} & 60.2 & 44.7 & 51.1 & 52.0 & 67.5 & 61.2 & 66.8 & 57.2 & 60.9 \\
NovaCov~\cite{NovaCov} & 62.4 & 46.8 & 48.6 & 52.7 & 68.4 & 61.4 & 67.9 & 57.5 & 61.6 \\
\noalign{\begingroup\color{ebbrowblue}\hrule height 9.5pt\endgroup\vskip -9.5pt}
\textbf{Ebb (ours)} & 62.1 & \textbf{47.4} & \textbf{51.7} & \textbf{53.7} & \textbf{69.8} & \textbf{62.4} & \textbf{68.2} & \textbf{58.1} & \textbf{62.4} \\
\bottomrule
\end{tabular*}
\end{table*}

\begin{figure*}[t]
\centering
\includegraphics[width=0.94\linewidth]{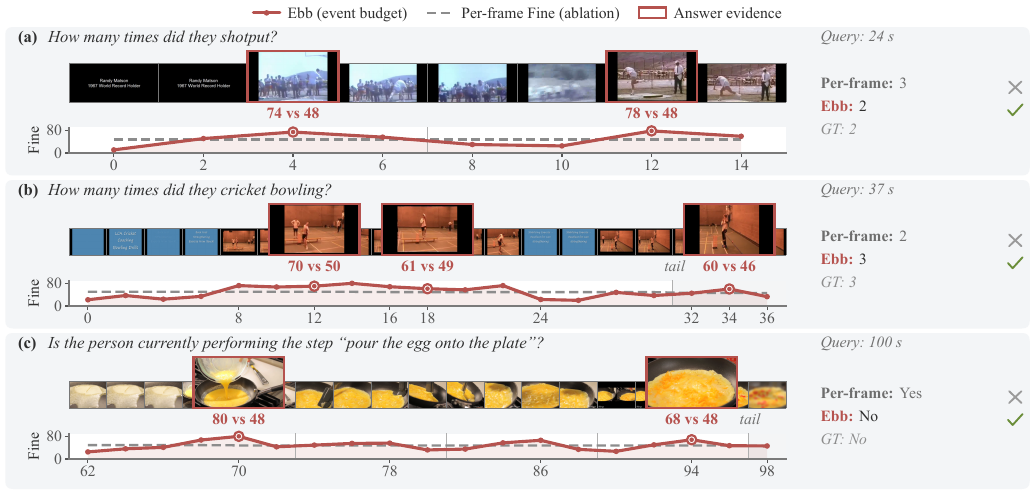}
\caption{\textbf{Qualitative examples on OVO-Bench.} Fine tokens per frame under Ebb and its per-frame variant (\cref{tab:budget-unit}, second row), which differ only in how the Fine budget is allocated. Vertical lines mark event boundaries, and the shaded region is the revisable tail at query time. Red boxes mark the answer evidence with the Fine counts of the two settings.}
\label{fig:qualitative}
\end{figure*}

\begin{table}[t]
\centering\small
\caption{\textbf{Results with LLaVA-Video-7B} ($K = 50$). SB: StreamingBench. $^\ddagger$ our reimplementation.}
\label{tab:backbones}
\begin{tabular}{lcc}
\toprule
 & \multicolumn{2}{c}{LLaVA-Video} \\
\cmidrule(lr){2-3}
Method & OVO & SB \\
\midrule
ReKV$^\dagger$~\cite{ReKV} & 51.3 & 72.2 \\
STC~\cite{STC} & 47.8 & 68.5 \\
NovaCov$^\ddagger$~\cite{NovaCov} & 49.8 & 70.7 \\
Ebb & 50.5 & 72.7 \\
\bottomrule
\end{tabular}
\end{table}

\paragraph{Streaming benchmarks.} Ebb achieves the best Overall score on both streaming benchmarks: 53.7 on OVO-Bench and 69.8 on StreamingBench, 1.0 and 1.4 points above NovaCov and 1.7 and 2.3 points above StreamingTOM, which also keeps 50 tokens per frame. The gains are not uniform across task groups. On Real-Time perception, Ebb is on par with NovaCov (62.1 vs.\ 62.4) and slightly below it on spatial understanding, where an answer often hinges on detail within a single frame. The gains concentrate on Forward active responding (51.7 vs.\ 48.6), driven by Clues Reveal Responding (65.0 vs.\ 52.1), with a smaller gain on Backward tracing (47.4 vs.\ 46.8). Clues Reveal Responding asks the model to respond only once the decisive clue has appeared, which typically occupies a few frames of an otherwise static event; a per-frame quota caps exactly these frames. These tasks ask how an event unfolds across frames, which a budget shared within the event, together with reading complete events, preserves; \cref{sec:memory} separates the two factors.

\paragraph{Offline benchmarks.} Ebb reaches 62.4 on EgoSchema, 68.2 on MLVU, and 58.1 on VideoMME, 1.0, 0.3, and 0.6 points above NovaCov, and 62.4 on average over the five benchmarks, 0.8 points above NovaCov. With ReKV retrieval, the readout used by NovaCov, Ebb reaches 62.1 on EgoSchema, 68.3 on MLVU, and 57.9 on VideoMME, still 0.7, 0.4, and 0.4 points above the reported results of NovaCov, so the offline gains are not an artifact of the readout (Appendix~E).

\paragraph{Budgets and backbones.} \cref{fig:teaser}c varies the retention ratio on OVO-Bench from 12\% to 71\% ($K$ from 24 to 140); baseline curves at 25\% and above are taken from NovaCov~\cite{NovaCov}, and NovaCov below 25\% uses our reimplementation. Ebb leads at every ratio and exceeds uncompressed ReKV (52.9) from 25\% onward. Its accuracy saturates at 54.3 from $K = 100$, whereas NovaCov stays around 52.7 above 25\% and drops to 50.1 at 12\%; the gap therefore widens from 1.0 to 2.0 points as the budget shrinks, and at 12\% Ebb (52.1) still outperforms STC (50.6) and VidCom2 (50.4) at 25\%. StreamingBench results under different budgets are in Appendix~E. On LLaVA-Video-7B~\cite{LLaVAVideo}, Ebb halves the drop of NovaCov on OVO-Bench (0.8 vs.\ 1.5 points below uncompressed ReKV) and exceeds uncompressed ReKV on StreamingBench (72.7 vs.\ 72.2; NovaCov 70.7), \cref{tab:backbones}.

\subsection{Event Budgets and Event Memory}
\label{sec:memory}

\begin{table*}[t]
\centering
\caption{\textbf{Ablations on OVO-Bench ($K = 50$).} (a) Budget unit and (b) components use the readout of Ebb. (c) Memory readout; Event retr. and Recent use a budget of 3,200 visual tokens, and ReKV retr. follows the original ReKV setting; for uncompressed ReKV, the time-based readout reads the most recent frames. Segmentation ablations are in Appendix~E.}
\label{tab:ablations}
\begin{minipage}[t]{0.355\textwidth}
\centering\fontsize{8}{9.5}\selectfont
\setlength{\tabcolsep}{3pt}
\textbf{(a) Budget unit}\par\smallskip
\phantomsubcaption\label{tab:budget-unit}
\begin{tabular}{@{}p{.18\linewidth}p{.49\linewidth}p{.25\linewidth}@{}}
\toprule
Global & Fine & OVO-Bench \\
\midrule
per frame & per frame & 51.4 \\
per event & per frame & 52.3 \\
per event & novelty quotas & 53.0 \\
per event & shared (Ebb) & \textbf{53.7} \\
\bottomrule
\end{tabular}
\end{minipage}\hfill
\begin{minipage}[t]{0.285\textwidth}
\centering\fontsize{8}{9.5}\selectfont
\setlength{\tabcolsep}{3pt}
\textbf{(b) Components}\par\smallskip
\phantomsubcaption\label{tab:components}
\begin{tabular}{@{}p{.65\linewidth}p{.29\linewidth}@{}}
\toprule
Variant & OVO-Bench \\
\midrule
Global tokens only & 43.0 \\
Fine tokens only & 52.6 \\
w/o conditioning on Global & 53.1 \\
\shortstack[l]{NovaCov~\cite{NovaCov}\\coverage objective} & 52.4 \\
Ebb & \textbf{53.7} \\
\bottomrule
\end{tabular}
\end{minipage}\hfill
\begin{minipage}[t]{0.335\textwidth}
\centering\fontsize{8}{9.5}\selectfont
\setlength{\tabcolsep}{3pt}
\textbf{(c) Memory readout}\par\smallskip
\phantomsubcaption\label{tab:memory}
\begin{tabular}{@{}lccc@{}}
\toprule
Method & ReKV retr. & Event retr. & Recent \\
\midrule
ReKV$^\dagger$~\cite{ReKV} & 52.9 & --- & 52.4 \\
NovaCov$^\ddagger$~\cite{NovaCov} & 52.5 & 53.0 & 52.6 \\
Ebb & 52.9 & 53.3 & \textbf{53.7} \\
\bottomrule
\end{tabular}
\end{minipage}
\end{table*}

\begin{table}[t]
\centering\small
\setlength{\tabcolsep}{4pt}
\caption{\textbf{Efficiency on OVO-Bench} (same hardware, each method using its default readout as in \cref{tab:main}). TTFT is averaged over all 3,035 OVO-Bench questions. TTFT and background (BG) time per frame in ms; BG\,\% is its share of the 2\,s interval at 0.5\,fps. JIT computes the tail when the question arrives. TFLOPs measure prefill compute per video, excluding repeated background tail computation.}
\label{tab:efficiency}
\begin{tabular}{lccccc}
\toprule
Method & Acc. & TTFT & BG & BG\,\% & TFLOPs \\
\midrule
ReKV$^\dagger$~\cite{ReKV} & 52.9 & 340.8 & -- & -- & 496.3 \\
NovaCov$^\ddagger$~\cite{NovaCov} & 52.5 & 332.5 & -- & -- & 112.1 \\
StreamingTOM$^*$~\cite{StreamingTOM} & 52.0 & 310.5 & -- & -- & 112.1 \\
Ebb (JIT) & 53.7 & 352.4 & -- & -- & 125.2 \\
Ebb (tail) & 53.7 & \textbf{288.4} & 181.7 & 9.1 & 110.6 \\
\bottomrule
\end{tabular}
\end{table}

Ebb reads complete events, whereas the baselines in \cref{tab:main} use ReKV's question-based retrieval. \cref{tab:memory} separates the two factors by evaluating Ebb, our reimplementation of NovaCov, and uncompressed ReKV under three readouts: ReKV retrieval of frame-level KV blocks, question-based retrieval of complete events, and the most recent complete events by time. Ebb leads NovaCov under every readout (by 0.4, 0.3, and 1.1 points), so the gain is not an artifact of the readout, and under ReKV retrieval it already matches uncompressed ReKV (52.9) with about a quarter of its visual tokens. Question-based event retrieval helps both methods similarly (+0.4 and +0.5). The time-based readout, which reads the recent stream without the question to filter it, improves Ebb by 0.8 points but NovaCov by only 0.1, and lowers uncompressed ReKV to 52.4 because the context then holds only the last few uncompressed frames. We attribute this to how much of each event the retained tokens explain: without the question to choose the context, jointly selected events carry more of what happened. Event-level budgets and event-level memory are therefore complementary, and the time-based readout, which is ready before the question arrives, is part of the design.

\subsection{Ablation Studies}
\label{sec:ablations}

\paragraph{Budget unit.} Event budgets drive the gain (\cref{tab:budget-unit}). Running Ebb frame by frame costs 2.3 points. Making Global tokens event-level adds 0.9 points, and sharing the Fine budget within the event adds 1.4. Novelty quotas recover only half of the latter (0.7 of 1.4): joint selection determines per-frame counts and how tokens complement one another across frames, which preallocation cannot capture.

\paragraph{Components.} Global tokens alone are far from sufficient (43.0), and Fine tokens alone fall 1.1 points short of Ebb (\cref{tab:components}). Removing the conditioning on Global tokens lowers accuracy by 0.6 points on OVO-Bench and 1.2 on StreamingBench (Appendix~E), so the Global tokens matter also by redirecting the Fine budget. Replacing the residual-energy objective with the coverage objective of NovaCov, within the same event-level framework, yields 52.4, on par with NovaCov under the same readout (52.6, \cref{tab:memory}): the gain requires an objective conditioned on the received content and comparable across frames.

\paragraph{Event segmentation.} Adaptive boundaries outperform fixed windows at length 16 by 1.1 points, while tested adaptive settings score 53.1--53.7 (Appendix~E).

\subsection{Efficiency Analysis}
\label{sec:efficiency}

Over all 3,035 OVO-Bench questions, Ebb's mean time to first token (TTFT) is 352.4 ms when the tail is computed just in time. The revisable tail moves selection and tail prefill into the idle time between frames and reduces TTFT to 288.4 ms, compared with 332.5 ms for NovaCov and 310.5 ms for StreamingTOM (\cref{tab:efficiency}). Part of the gap to NovaCov comes from the readout, which needs no retrieval at answering time. The JIT and tail rows use the same readout. The recorded JIT/tail pair differs on one of 3,035 answers. Both scores round to 53.7, and Appendix~C documents the unresolved payload difference. The price is background computation of 181.7 ms per frame on average, 9.1\% of the 2 s frame interval, and 640 ms (32\%) at the 95th percentile when the tail reaches 16 frames; no frame exceeded the interval (source pending, Appendix~C). A missing prepared version uses the JIT path (Appendix~C). Ebb keeps the same number of visual tokens per frame on average as fixed-quota methods, so its KV cache matches theirs; the tail adds at most 800 tokens, which are replaced rather than accumulated when re-selected.

\subsection{Qualitative Analysis}
\label{sec:qualitative}

\cref{fig:qualitative} compares Ebb and its per-frame variant (\cref{tab:budget-unit}, second row) under the same objective and readout. Fixed Fine quotas (up to rounding) cap action frames and spend tokens on title cards and repeated frames already explained by Global tokens. Ebb reallocates tokens to changing frames within each event (\cref{cor:quota}), preserving the queried detail: Ebb answers correctly; the per-frame variant fails. This allocation is not specific to these examples: across committed events on OVO-Bench, Ebb gives 18.5\% of frames fewer than 10 Fine tokens and 24.4\% more than 80, whereas the per-frame variant gives every frame 48--50 (source pending, Appendix~E).

\section{Conclusion}
\label{sec:conclusion}

We revisited a premise shared by streaming visual token compression: that the number of tokens a frame keeps must be fixed when the frame arrives. A feature-coverage measure of conditional token demand shows that this per-frame budget assumption misallocates tokens within events, and separating answerability from finalization removes the apparent conflict with streaming. Ebb makes the event the unit of budgeting, finalization, and memory, improving accuracy at the same budget. Learned event boundaries and budgets that also adapt across events are directions for future work.

\paragraph{Limitations.} Boundaries from color statistics may not align with semantic events, and the revisable tail relies on idle time between frames. We evaluate training-free compression on 7B backbones at 0.5 fps.

\section*{LLM Usage Statement}
\label{sec:llm-usage}
OpenAI ChatGPT and Codex were used to assist with Chinese-to-English translation, English editing and manuscript organization, LaTeX typesetting, literature search and reference checking, and Python code for figure preparation and numerical consistency checks. The authors are responsible for the submitted content.

{\small
\bibliographystyle{ieeenat_fullname}
\bibliography{refs}
}
\end{document}


\twocolumn[{
\begin{center}
{\Large\bf Ebb: Event-Level Token Budgets for Streaming Video LLMs\\[4pt]
\large Supplementary Material}\\[12pt]

\end{center}
}]

This supplement gives the construction of the Global tokens (\cref{app:global}), implementation details (\cref{app:impl}), the revisable tail (\cref{app:tail}), proofs (\cref{app:proofs}), additional results (\cref{app:results}), details of the NovaCov reimplementation (\cref{app:novacov}), the definition of conditional token demand (\cref{app:demand}), and the benchmarks and backbones (\cref{app:bench}). Equations, tables, and figures in this document carry the prefix S; unprefixed numbers refer to the main paper.

\appendix
\renewcommand{\thesection}{\Alph{section}}

\section{Global Tokens}
\label{app:global}

\subsection{Regional pooling and two-anchor clustering}

Let an event contain $T$ frames with projected features $X_{t,p}\in\R^{D}$ on the $14\times14$ grid. The grid is divided into four fixed $7\times7$ regions $R_1,\dots,R_4$. For frame $t$ and region $r$, the regional mean is
\begin{equation}
z_{t,r}=\frac{1}{49}\sum_{p\in R_r}X_{t,p}.
\label{eq:regmean}
\end{equation}
Clustering is performed independently in each region. Let $c_{uv}$ be the cosine similarity between $z_{u,r}$ and $z_{v,r}$. The first representative is the frame most similar to the others on average, $a_1=\argmax_u T^{-1}\sum_v c_{uv}$. If $T>1$, the second is the frame least similar to it, $a_2=\argmin_{v\neq a_1}c_{a_1v}$. Every other frame joins the representative to which it is more similar, and each representative stays in its own group. Ties are broken by the earlier frame when choosing representatives and by the first representative when assigning frames. Each region therefore has two nonempty groups when $T>1$ and one group when $T=1$.

For a group $C$ with representative $a$, the pooling weights are
\begin{equation}
w_{t,C}=
\begin{cases}
1, & C=\{a\},\ t=a,\\
3/4, & |C|>1,\ t=a,\\
1/\bigl(4(|C|-1)\bigr), & |C|>1,\ t\in C\setminus\{a\},\\
0, & t\notin C,
\end{cases}
\label{eq:weights}
\end{equation}
and the Global token is $g_{r,C}=\sum_t w_{t,C}\,z_{t,r}$. The weights are nonnegative and sum to one, and the representative carries three quarters of the weight. Each Global token takes the timestamp of the latest frame in its group. A finalized event thus has eight Global tokens when $T>1$ and four when $T=1$. The tail (Sec.~3.4) has no clustering yet: each tail frame contributes its four regional means, so a tail of $n$ frames has $4n$ Global and $46n$ Fine tokens at $K=50$.

\subsection{Pooling and membership matrices}

Index a patch by $i=(t,p)$ and a pooling group by $m=(r,C)$. With $n=196T$ and $M$ groups, define $A\in\R^{M\times n}$ and $P\in\{0,1\}^{n\times M}$ by
\begin{equation}
A_{m,(t,p)}=\frac{w_{t,C}}{49}\,\mathbf 1[p\in R_r],\qquad
P_{(t,p),m}=\mathbf 1[t\in C,\ p\in R_r].
\label{eq:AP}
\end{equation}
Every patch belongs to exactly one group, so each row of $P$ has a single one. Different groups have disjoint supports, so $(AP)_{m\ell}=0$ for $m\neq\ell$, and $(AP)_{mm}=\sum_{t\in C}w_{t,C}\sum_{p\in R_r}\frac{1}{49}=1$. Hence $AP=I_M$, $G=AX$, and $A\bar X=APG=G$. For the tail, each group is a single frame--region pair and its 49 entries in $A$ equal $1/49$.

\paragraph{Identical features.} If $X_{t,p}=x$ for all $t,p$, every regional mean equals $x$, every Global token equals $x$ because the weights sum to one, and every row of $\bar X=PG$ equals $x$. Thus $\bar X=X$ and the residual is zero, for any weights that sum to one, including the unequal weights in~\eqref{eq:weights}.

$A$ and $P$ depend on the input through the clustering, but they are fixed during the greedy selection of an event, and all statements in \cref{app:proofs} hold them fixed.

\section{Implementation Details}
\label{app:impl}

\subsection{Event segmentation}

\paragraph{Frame descriptor.} Each sampled RGB frame is resized to $32\times32$ with box filtering, scaled to $[0,1]$, and converted to HLS, which gives a hue $H_p\in[0,1)$, a lightness $L_p\in[0,1]$, and a saturation $S_p\in[0,1]$ at each of the 1,024 positions $p$; achromatic pixels have hue zero. For two frames $a$ and $b$, with $\delta_p=|H^a_p-H^b_p|$,
\begin{align}
d_H(a,b)&=\frac{1}{1024}\sum_p 2\min(\delta_p,1-\delta_p)\min(S^a_p,S^b_p),\\
d_L(a,b)&=\frac{1}{1024}\sum_p |L^a_p-L^b_p|,\\
d_S(a,b)&=\frac{1}{1024}\sum_p |S^a_p-S^b_p|,\\
d(a,b)&=\tfrac13\bigl[d_H(a,b)+d_L(a,b)+d_S(a,b)\bigr].
\end{align}
The hue difference is circular and weighted by the smaller saturation, so that the unstable hue of nearly gray pixels contributes little. The descriptor is computed on raw frames and does not depend on the backbone.

\paragraph{Boundary rule.} Let $a$ be the first frame of the current event and $p$ the preceding frame. Before an incoming frame $x$ is appended, the current event is closed if it has at least four frames and either $d(p,x)>\theta$, or $d(a,x)>\theta$ on two consecutive arrivals; $x$ then opens a new event. Independently, an event is closed after its 16th frame. At the end of a stream, the remaining frames form a final event, which can be shorter than four frames.

\paragraph{Threshold.} We set $\theta=0.163$ once and keep it fixed for all benchmarks, budgets, and backbones. Halving or doubling $\theta$ changes OVO-Bench Overall by at most 0.6 points (\cref{tab:seg}).

\subsection{Conditional covariance and greedy updates}

With $\Sigma=H^{-1}$, the covariance conditioned on the Global tokens is
\begin{equation}
\Sigma_G=\Sigma-\Sigma A^\top(A\Sigma A^\top)^{-1}A\Sigma.
\label{eq:sigmaG}
\end{equation}
$A\Sigma A^\top$ is positive definite because the rows of $A$ are nonzero with disjoint supports and $\Sigma\succ0$. The general form $\Sigma_S$ after selecting $S$ is~\eqref{eq:sigmaS}, and its rank-one update is~\eqref{eq:rank1}.

\paragraph{Separable structure.} The four regional subgraphs are disconnected, so $H$ is block diagonal over regions. In region $q$, $H_q=I+L_t+\gamma L_s$ is a Kronecker sum of path Laplacians of lengths $T$, $7$, and $7$. Its eigenvectors are products of DCT-II vectors, with eigenvalues $1+\lambda^{(T)}_a+\gamma(\lambda^{(7)}_b+\lambda^{(7)}_c)$, where $\lambda^{(m)}_a=2-2\cos(\pi a/m)$. Columns of $\Sigma_q=H_q^{-1}$ are therefore computed on demand by separable transforms in $O(n_q(T+14))$ time, with $n_q=49T$, and $\Sigma_q$ is never formed. Within a region, each row of $A$ has the form $a_\ell^\top\otimes\frac{1}{49}\mathbf 1^\top$, where $a_\ell\in\R^T$ holds the temporal weights of group $\ell$. The constant vector lies in the kernel of the spatial Laplacian, so $\Sigma_q(a_\ell\otimes\mathbf 1)=(Ja_\ell)\otimes\mathbf 1$ with $J=(I+L_t)^{-1}$. Stacking the weights as $\mathsf a\in\R^{m_q\times T}$ gives
\begin{equation}
\Sigma_{G,q}=\Sigma_q-\tfrac{1}{49}\bigl(J\mathsf a^\top(\mathsf aJ\mathsf a^\top)^{-1}\mathsf aJ\bigr)\otimes\mathbf 1\mathbf 1^\top,
\end{equation}
so the Global correction costs $O(T^2)$ per column.

\paragraph{Low-rank updates.} Write $X'=X-\bar X$. The selector maintains
\begin{equation}
\Sigma_S=\Sigma_G-UU^\top,\qquad R_S=X'-UW,
\end{equation}
where each step appends one column to $U$ and one row to $W$ in the affected region (\cref{alg:select}). The squared residual norms $r_i=\|R_S[i]\|_2^2$ and variances $v_i=\Sigma_S[i,i]$ are updated in place, so each step costs one covariance column and one feature--vector product per region.

\begin{algorithm}[t]
\caption{Event residual selection}
\label{alg:select}
\begin{algorithmic}[1]
\Require features $X$ of $T$ frames, budget $K$, role (event or tail)
\State build $A,P,G$ for the role (\cref{app:global}); $\bar X\gets PG$
\State $k\gets KT-|G|$, $S\gets\emptyset$
\For{each region $q$}
  \State $U_q\gets[\,]$, $W_q\gets[\,]$
  \State $r_i\gets\|X_i-\bar X_i\|_2^2$, $v_i\gets\Sigma_{G,q}[i,i]$ for $i$ in $q$
\EndFor
\For{$s=1,\dots,k$}
  \State $j\gets\argmax_{i\notin S} r_i/v_i$ over all regions
  \State \hspace{1em}(ties: smallest patch index)
  \State $q\gets$ region of $j$, $v\gets v_j$
  \State $c\gets\Sigma_{G,q}[:,j]-U_qU_q[j,:]^\top$
  \State $u\gets c/\sqrt v$
  \State $w\gets(X_j-\bar X_j-U_q[j,:]W_q)/\sqrt v$
  \State $h\gets(X_q-\bar X_q)w^\top-U_q(W_qw^\top)$
  \State $r_i\gets r_i-2u_ih_i+u_i^2\|w\|_2^2$ for $i$ in $q$
  \State $v_i\gets v_i-u_i^2$ for $i$ in $q$
  \State append $u$ to $U_q$, $w$ to $W_q$; $S\gets S\cup\{j\}$
\EndFor
\State \Return $G$ and the original rows $X_S$, in source order
\end{algorithmic}
\end{algorithm}

\paragraph{Numerical precision.} Selection runs in FP64; Fine tokens are passed to the language model as the original FP16 features. A candidate is eligible only if its conditional variance exceeds $128\,\epsilon_{64}\max_i(H_q^{-1})_{ii}$, where $\epsilon_{64}$ is the FP64 machine epsilon; candidates below this level have zero gain in exact arithmetic (\cref{app:proofs}).

\subsection{Complexity}

For an event with $T$ frames, $n=196T$ candidates, and $k$ Fine tokens, selection takes
\begin{equation}
O\bigl(knD+nk^2+k^2D+knT+T^2D\bigr)
\end{equation}
time and $O(nD+nk+kD)$ memory. Since the regions are disconnected, each update touches only $n/4$ rows. The cost is bounded because $T\le16$: at $K=50$, $n\le3{,}136$ and $k\le792$.

\subsection{Model, input, and decoding}

\cref{tab:config} lists the configuration. We use the checkpoint \texttt{llava-hf/llava-onevision-qwen2-7b-ov-hf} within ReKV~\cite{rekv}. Frames are sampled at 0.5\,fps using decoder timestamps, and a question asked at time $\tau$ sees only frames with timestamps before $\tau$. Frames are resized to $384\times384$ and normalized with mean and standard deviation 0.5; the vision tower, projector, and spatial pooling give 196 tokens per frame.

The system prompt is ``You are a helpful assistant.'' in the native Qwen chat template. Multiple-choice prompts give the question and lettered options and ask for the letter; SSR and CRR ask for ``Yes'' or ``No'', and REC asks for a count. Decoding is greedy with at most 128 new tokens. TTFT is measured in a separate pass that generates a single token. OVO-Bench Overall is the mean of the three category means, each the mean of its task scores, with the official answer extraction; StreamingBench compares the first character of the response with the correct option. Experiments use one NVIDIA GeForce RTX 5090 (32\,GB), Python 3.11, PyTorch 2.8, and Transformers 4.45.

\begin{table}[t]
\centering
\caption{Default configuration (LLaVA-OV-7B).}
\label{tab:config}
\small
\begin{tabular}{@{}ll@{}}
\toprule
Item & Value\\
\midrule
Backbone & LLaVA-OneVision-Qwen2-7B\\
Tokens per frame / dim. & $14\times14$ / 3,584\\
Model / selector precision & FP16 / FP64\\
Average budget $K$ & 50 (24--140 in Fig.~1c)\\
Spatial weight $\gamma$ & 0.25\\
Event length & 4--16 frames (shorter at stream end)\\
Threshold $\theta$ & 0.163\\
Anchor weight & 3/4 (1 for singletons)\\
Sampling rate & 0.5\,fps\\
Readout budget & 3,200 visual tokens\\
ReKV local tokens / top-$k$ & 15,000 / 64 blocks\\
ReKV cached blocks & 128\\
Decoding & greedy, $\le128$ new tokens\\
\bottomrule
\end{tabular}
\end{table}

\section{Revisable Tail}
\label{app:tail}

\subsection{Versioning and question arrival}

Each prepared tail is stored with a version that identifies the committed history (the number of committed events and the events chosen for readout) and the tail frames (their IDs and timestamps). A prepared tail is used only if its version equals the version required at the question time. A single lock serializes frame processing and answering (\cref{alg:tail}). A preparation is published atomically when it completes, and a preparation that has been invalidated is never published. A question that arrives during a preparation waits for it and then uses the matching version; if no matching version exists, it runs the just-in-time (JIT) path, which computes the same inputs. In our evaluation, each question is answered after all frames before its timestamp have been processed, so the reported TTFT does not include waiting for a preparation in progress. If questions arrive uniformly in time, such waiting affects a fraction of questions equal to the background share of the frame interval (9.1\% on average).

When an event closes, its final selection starts again from the original features with event-level Global tokens (\cref{app:global}). The result is prefilled once and appended to the history, which is never recomputed; the tail results are discarded.

\begin{algorithm}[t]
\caption{Revisable tail}
\label{alg:tail}
\begin{algorithmic}[1]
\Procedure{OnFrame}{$f$}
  \State acquire lock; run the boundary detector
  \If{an event $e$ closes}
    \State invalidate the prepared tail
    \State select tokens of $e$ (\cref{alg:select}, event role)
    \State prefill them once and append to the history
  \EndIf
  \State $v\gets$ version of the current open prefix
  \If{the prepared tail has version $v$}
    \State release lock; \Return
  \EndIf
  \State select prefix tokens (\cref{alg:select}, tail role)
  \State gather the history readout; prefill the prefix after it
  \State publish the prepared tail with version $v$; release lock
\EndProcedure
\Procedure{OnQuestion}{$q$}
  \State acquire lock; $v\gets$ version required at $q$
  \If{a prepared tail has version $v$}
    \State reuse its KV cache
  \Else
    \State run the JIT path (select, gather, prefill)
  \EndIf
  \State prefill $q$, decode greedily; restore state; release lock
\EndProcedure
\end{algorithmic}
\end{algorithm}

\subsection{Positions and readout}

Committed tokens are ordered by source timestamp; within a timestamp, Fine tokens (by patch index) precede Global tokens (by region). In the tail, each frame contributes its four Global tokens followed by its Fine tokens. Language-model positions follow this order. The tail always occupies the positions right after the last committed event, so each revision discards the previous tail KV and prefills from that position without touching the history.

The time-based readout adds whole committed events backward from the most recent one until the next event would exceed 64 frames, or 3,200 visual tokens together with the tail. Offline, Ebb instead retrieves question-relevant complete events: the ReKV retrieval scores of the blocks are aggregated within each committed event, and the highest-scoring events are read whole under the same 3,200-token budget.

\subsection{Background cost}

For each arriving frame, the background work consists of boundary detection, selection over the $n$ tail frames, and prefill of $50n\le800$ tokens; when an event closes, it also includes the final selection and prefill of that event. Over all 83,799 sampled OVO-Bench frames, the background time is 181.7\,ms per frame on average, 9.1\% of the 2\,s interval. When the tail reaches 16 frames, it is 640\,ms (32\%) at the 95th percentile and 1,400\,ms at most; no frame exceeds the interval.

Because every prefix is prefilled, an event of $T$ frames incurs $\sum_{n=1}^{T}50n=25T(T+1)$ tail-prefill tokens, \eg, 6,800 for $T=16$, compared with 800 for its single commit. This repeated work runs in the idle time between frames and is excluded from the TFLOPs in Table~4; the JIT setting avoids it at a TTFT of 352.4\,ms with the same accuracy. At higher frame rates, if the preparation for the latest prefix has not finished when a question arrives, the question uses the JIT path.

\paragraph{TFLOPs accounting.} The TFLOPs in Table~4 count the prefill of the language model per video with the same operator counter for all methods; the computation of the token selectors is not included. NovaCov and StreamingTOM use the same backbone and keep 50 tokens per frame, so their inputs, prefill calls, and context shapes are identical, and both give 112.05 TFLOPs although they select different tokens. For Ebb (tail), all tail prefills run in the background and none of them is included in this count; Ebb (JIT) includes the tail prefilled when each question arrives.

\subsection{JIT and tail answers}

The JIT and tail settings differ in one of the 3,035 OVO-Bench answers, an SSR question, and both reach 53.7 Overall. The difference comes from floating-point nondeterminism (Sec.~4.5).

\section{Proofs}
\label{app:proofs}

\subsection{Setup and reconstruction}

Fix an event, its features $X$, its pooling groups, and the matrices $A$ and $P$. Let $H\succ0$, $\Sigma=H^{-1}$, $G=AX$, $\bar X=PG$, and $X'=X-\bar X$. Since $AP=I$, $AX'=0$. For a set $S$ of selected positions, let
\begin{equation}
C_S=\begin{bmatrix}A\\ I_S\end{bmatrix},\qquad K_S=C_S\Sigma C_S^\top,
\end{equation}
where $I_S$ extracts the rows in $S$ and $^\dagger$ denotes the Moore--Penrose inverse. The constraints of Eq.~(4) read $C_SZ=C_SX'$ and are consistent, since $Z=X'$ satisfies them.

\begin{lemma}[Reconstruction]
\label{lem:recon}
The minimizer of Eq.~(4) is unique and
\begin{align}
\hat Z_S&=\Sigma C_S^\top K_S^\dagger C_SX',\\
\Sigma_S&=\Sigma-\Sigma C_S^\top K_S^\dagger C_S\Sigma,\label{eq:sigmaS}\\
R_S&=\Sigma_SHX'.\label{eq:res}
\end{align}
Moreover, $\Sigma_S\succeq0$, $\Sigma_SH\Sigma_S=\Sigma_S$, and
\begin{equation}
E(S)=\tr\bigl(X'^\top H\Sigma_SHX'\bigr).
\label{eq:energy}
\end{equation}
\end{lemma}

\begin{proof}
Set $Y=H^{1/2}Z$ and $B_S=C_SH^{-1/2}$. The problem becomes minimizing $\|Y\|_F$ subject to $B_SY=C_SX'$, whose unique solution is $Y=B_S^\top(B_SB_S^\top)^\dagger C_SX'$; this gives $\hat Z_S$. $Q_S=I-B_S^\top(B_SB_S^\top)^\dagger B_S$ is the orthogonal projector onto $\ker B_S$, so $\Sigma_S=H^{-1/2}Q_SH^{-1/2}\succeq0$ and $\Sigma_SH\Sigma_S=\Sigma_S$. Since $R_S=X-\bar X-\hat Z_S=X'-\hat Z_S$, we obtain~\eqref{eq:res}, and substituting it into $\tr(R_S^\top HR_S)$ gives~\eqref{eq:energy}.
\end{proof}

\subsection{Proposition 1}

Let $q_t\ge0$ be integer Fine quotas with $\sum_tq_t=k$, after charging the same $M$ Global tokens to both settings. The frames partition the candidates, so any $S$ with $|S\cap I_t|\le q_t$ for all $t$ satisfies $|S|=\sum_t|S\cap I_t|\le k$. The per-frame feasible set is therefore contained in $\{S:|S|\le k\}$, and $\min_{|S|\le k}J(S)\le\min_{\text{per-frame}}J(S)$ for every loss $J$. The inclusion also holds when each quota must be met with equality. \hfill$\square$

\subsection{Proposition 2}

Let $j\notin S$, $c=\Sigma_Se_j$, and $v_j=e_j^\top\Sigma_Se_j$. If $v_j>0$, adding $j$ gives
\begin{align}
\Sigma_{S\cup\{j\}}&=\Sigma_S-\frac{cc^\top}{v_j},\label{eq:rank1}\\
R_{S\cup\{j\}}&=R_S-\frac{c\,R_S[j]}{v_j}.
\end{align}
Indeed, in the coordinates of the proof of \cref{lem:recon}, adding $j$ removes from $Q_S$ the projector onto the normalized projection of $H^{-1/2}e_j$ onto $\ker B_S$, whose squared norm is $v_j$; this also covers redundant earlier observations. By~\eqref{eq:energy} and $R_S[j]=c^\top HX'$,
\begin{equation}
E(S)-E(S\cup\{j\})=\frac{\|c^\top HX'\|_2^2}{v_j}=\frac{\|R_S[j]\|_2^2}{v_j}=s(j\mid S).
\end{equation}
If $v_j=0$, positive semidefiniteness gives $c=0$, hence $R_S[j]=0$: the observation is already implied and the reduction is zero, and we set $s(j\mid S)=0$. The energy is thus nonincreasing, and along a greedy sequence its decrease is the sum of the selected scores. \hfill$\square$

\subsection{Linear-readout bound}

For every fixed $b\in\R^n$,
\begin{equation}
\|b^\top(X-\hat X_S)\|_2\le\sqrt{E(S)\;b^\top\Sigma_Sb}.
\end{equation}
By \cref{lem:recon}, $\Sigma_SHR_S=R_S$, so $b^\top R_S=(H^{1/2}\Sigma_Sb)^\top(H^{1/2}R_S)$, and Cauchy--Schwarz bounds its squared norm by $(b^\top\Sigma_SH\Sigma_Sb)\tr(R_S^\top HR_S)=b^\top\Sigma_Sb\cdot E(S)$. For nested selections, $E(S)$ decreases and~\eqref{eq:rank1} gives $\Sigma_{S\cup\{j\}}\preceq\Sigma_S$, so both factors are nonincreasing. Taking $b=e_i$ bounds the error of one token, and $b=e_v-e_u$ bounds the error of a temporal or spatial difference. The bound concerns a linear readout of the features; the accuracy of the language model is evaluated empirically. \hfill$\square$

\subsection{Theorem 1}

Let $\Phi(S)=E(\emptyset)-E(S)$, $k=k_e>0$, and $\Delta(T\mid L)=\Phi(L\cup T)-\Phi(L)$ for disjoint $L,T$. We use the submodularity ratio~\cite{daskempe}
\begin{equation}
\eta=\min\Bigl(1,\inf_{(L,T)}\frac{\sum_{j\in T}\Delta(\{j\}\mid L)}{\Delta(T\mid L)}\Bigr),
\label{eq:eta}
\end{equation}
over disjoint pairs with $|L|\le k-1$, $1\le|T|\le k$, and $\Delta(T\mid L)>0$. Because $\Phi$ sums the energy gains of all feature channels, a single $\eta$ applies to all channels.

Let $O$ maximize $\Phi$ over at most $k$ positions and $S_i$ be the greedy set after $i$ steps. Monotonicity gives $\Delta(O\setminus S_i\mid S_i)\ge\Phi(O)-\Phi(S_i)$. If the right side is positive, \eqref{eq:eta} and $|O\setminus S_i|\le k$ give
\begin{equation}
\Phi(S_{i+1})-\Phi(S_i)\ge\frac1k\!\!\sum_{j\in O\setminus S_i}\!\!\Delta(\{j\}\mid S_i)\ge\frac{\eta}{k}\bigl[\Phi(O)-\Phi(S_i)\bigr],
\end{equation}
where the first inequality holds because greedy takes the largest marginal gain. Iterating from $\Phi(S_0)=0$,
\begin{equation}
\Phi(S_k)\ge\Bigl[1-\Bigl(1-\frac{\eta}{k}\Bigr)^k\Bigr]\Phi(O)\ge(1-e^{-\eta})\Phi(O).
\end{equation}
Monotonicity allows an optimum with fewer than $k$ positions to be padded, so the bound holds against the optimum over $|S|=k$. By Proposition~1, it also holds against the optimum of any per-frame quota. \hfill$\square$

\paragraph{A sufficient condition for $\eta$.} For a pair $(L,T)$, drop indices with $\Sigma_L[j,j]=0$, which have zero gain. Let $D=\mathrm{diag}(\Sigma_L[T,T])$, $B=D^{-1/2}\Sigma_L[T,T]D^{-1/2}$, and $Z=D^{-1/2}R_L[T]$. The single gains sum to $\|Z\|_F^2$ and the joint gain is $\tr(Z^\top B^\dagger Z)\le\|Z\|_F^2/\lambda^+_{\min}(B)$, since every column of $Z$ lies in the range of $B$. Hence $\eta\ge\min(1,\min_{(L,T)}\lambda^+_{\min}(B))$: $\eta$ is close to one when the conditional correlations among candidate tokens are weak. We do not estimate $\eta$ empirically.

\subsection{Corollary 1}

Fix a common state $S$. A quota-constrained choice in frame $a$ reduces the energy by at most $g_a(S)$, whereas the best candidate of frame $b$ reduces it by $g_b(S)$ (Proposition~2). The difference is at least $g_b(S)-g_a(S)$, which is positive only if $g_b(S)>g_a(S)$. The statement concerns a single decision at a common state; over several steps, the two choices lead to different states. \hfill$\square$

\section{Additional Results}
\label{app:results}

\subsection{OVO-Bench tasks and budgets}

\cref{tab:ovo} compares all OVO-Bench tasks at $K=50$, with their numbers of questions. Ebb is below NovaCov on spatial understanding (STU), and its largest gains are on CRR and EPM. \cref{tab:ovo_budget} gives Ebb at every budget of Fig.~1c, and \cref{tab:sb} gives all StreamingBench tasks for $K\in\{24,32,50\}$ on the 498-video, 2,495-question set. On OVO-Bench, Overall rises from 52.1 at $K=24$ to 54.3 at $K=100$ and stays at 54.3 at $K=140$. Forward active responding changes most, mainly through REC (20.9 to 30.4), while Backward stays between 47.0 and 47.9 at every budget. Below $K=50$, ACR and HLD increase while OCR and REC drop, which suggests that tasks that depend on fine detail in single frames are the first to suffer under small budgets.

\begin{table}[t]
\centering
\caption{OVO-Bench results per task at $K=50$. ReKV$^\dagger$ is uncompressed. ReKV and NovaCov are taken from~\cite{novacov}; StreamingTOM$^*$ uses its compression module in ReKV.}
\label{tab:ovo}
\small
\setlength{\tabcolsep}{4pt}
\begin{tabular}{@{}lr cccc@{}}
\toprule
Task & \#Q & ReKV$^\dagger$ & NovaCov & StreamingTOM$^*$ & Ebb\\
\midrule
OCR & 149 & 73.8 & 67.1 & 64.4 & 68.5\\
ACR & 109 & 56.0 & 57.2 & 55.0 & 56.0\\
ATR & 116 & 74.1 & 69.8 & 69.8 & 73.3\\
STU & 178 & 51.7 & 48.5 & 47.2 & 46.1\\
FPD & 101 & 70.3 & 73.3 & 68.3 & 69.3\\
OJR & 184 & 60.3 & 59.8 & 56.5 & 59.2\\
\textit{Real-Time} & -- & 64.4 & 62.4 & 60.2 & 62.1\\
\midrule
EPM & 297 & 54.2 & 52.5 & 50.8 & 56.2\\
ASI & 148 & 57.4 & 56.1 & 55.4 & 55.4\\
HLD & 186 & 28.5 & 31.7 & 28.0 & 30.6\\
\textit{Backward} & -- & 46.7 & 46.8 & 44.7 & 47.4\\
\midrule
REC & 698 & 25.4 & 28.8 & 27.8 & 26.4\\
SSR & 629 & 64.6 & 64.9 & 66.3 & 63.8\\
CRR & 240 & 53.3 & 52.1 & 59.2 & 65.0\\
\textit{Forward} & -- & 47.8 & 48.6 & 51.1 & 51.7\\
\midrule
Overall & 3,035 & 52.9 & 52.7 & 52.0 & 53.7\\
\bottomrule
\end{tabular}
\end{table}

\begin{table*}[t]
\centering
\caption{OVO-Bench results of Ebb per task at different budgets $K$ (tokens kept per frame on average).}
\label{tab:ovo_budget}
\small
\begin{tabular}{@{}lr cccccc@{}}
\toprule
Task & \#Q & $K=24$ & $K=32$ & $K=50$ & $K=60$ & $K=100$ & $K=140$\\
\midrule
Kept (\%) & -- & 12.2 & 16.3 & 25.5 & 30.6 & 51.0 & 71.4\\
\midrule
OCR & 149 & 60.4 & 64.4 & 68.5 & 68.5 & 67.8 & 70.5\\
ACR & 109 & 62.4 & 60.6 & 56.0 & 57.8 & 58.7 & 56.0\\
ATR & 116 & 70.7 & 70.7 & 73.3 & 72.4 & 74.1 & 73.3\\
STU & 178 & 45.5 & 45.5 & 46.1 & 46.6 & 46.1 & 49.4\\
FPD & 101 & 64.4 & 63.4 & 69.3 & 70.3 & 68.3 & 70.3\\
OJR & 184 & 56.0 & 57.6 & 59.2 & 57.1 & 58.7 & 59.2\\
\textit{Real-Time} & -- & 59.9 & 60.4 & 62.1 & 62.1 & 62.3 & 63.1\\
\midrule
EPM & 297 & 54.5 & 55.6 & 56.2 & 55.9 & 55.2 & 54.5\\
ASI & 148 & 52.7 & 53.4 & 55.4 & 55.4 & 56.8 & 57.4\\
HLD & 186 & 33.9 & 32.3 & 30.6 & 32.3 & 30.6 & 30.1\\
\textit{Backward} & -- & 47.0 & 47.1 & 47.4 & 47.9 & 47.5 & 47.4\\
\midrule
REC & 698 & 20.9 & 22.5 & 26.4 & 26.8 & 29.7 & 30.4\\
SSR & 629 & 62.6 & 63.3 & 63.8 & 64.4 & 66.0 & 64.7\\
CRR & 240 & 64.2 & 63.3 & 65.0 & 63.8 & 63.8 & 62.1\\
\textit{Forward} & -- & 49.2 & 49.7 & 51.7 & 51.6 & 53.1 & 52.4\\
\midrule
Overall & 3,035 & 52.1 & 52.4 & 53.7 & 53.9 & 54.3 & 54.3\\
\bottomrule
\end{tabular}
\end{table*}

\begin{table*}[t]
\centering
\caption{StreamingBench results of Ebb per task at different budgets (498 videos, 2,495 questions).}
\label{tab:sb}
\small
\begin{tabular}{@{}c ccccccccccc@{}}
\toprule
$K$ & CS & OP & ATP & PR & ACP & SU & EU & CT & TR & CR & Overall\\
\midrule
50 & 80.1 & 76.8 & 80.5 & 70.4 & 63.5 & 62.2 & 67.9 & 45.6 & 65.4 & 80.5 & 69.8\\
32 & 78.5 & 73.8 & 80.2 & 72.2 & 63.7 & 63.4 & 67.3 & 43.5 & 62.3 & 77.3 & 68.6\\
24 & 79.2 & 71.1 & 78.9 & 65.7 & 60.1 & 63.0 & 71.1 & 42.5 & 59.5 & 78.1 & 67.1\\
\bottomrule
\end{tabular}
\end{table*}

\subsection{Values in Figure 1c}

\cref{tab:fig1c} lists every point of Fig.~1c with its source. Baseline values at 25\% are published table values of~\cite{novacov}, values at 30, 50, and 70\% are read from its published curve, and NovaCov below 25\% uses our reimplementation (\cref{app:novacov}). Ebb keeps $K/196$ of the tokens.

\begin{table}[t]
\centering
\caption{Points in Fig.~1c (OVO-Bench Overall). Source: P, published table~\cite{novacov}; D, read from the published curve; R, our reimplementation, which gives 52.5 at $K=50$ (\cref{app:novacov}).}
\label{tab:fig1c}
\small
\setlength{\tabcolsep}{4pt}
\begin{tabular}{@{}cc c c ccc c@{}}
\toprule
$K$ & Ebb\,\% & Ebb & Base\,\% & NovaCov & STC & VidCom2 & Src.\\
\midrule
24 & 12.2 & 52.1 & 12.2 & 50.1 & -- & -- & R\\
32 & 16.3 & 52.4 & 16.3 & 51.4 & -- & -- & R\\
50 & 25.5 & 53.7 & 25 & 52.7 & 50.6 & 50.4 & P\\
60 & 30.6 & 53.9 & 30 & 52.6 & 51.4 & 50.7 & D\\
100 & 51.0 & 54.3 & 50 & 52.7 & 52.1 & 51.4 & D\\
140 & 71.4 & 54.3 & 70 & 52.8 & 52.5 & 52.1 & D\\
\bottomrule
\end{tabular}
\end{table}

\subsection{Offline benchmarks with ReKV retrieval}

In Table~1, Ebb retrieves question-relevant complete events on the offline benchmarks, while NovaCov uses ReKV retrieval. \cref{tab:offline} evaluates Ebb with ReKV retrieval as well. Ebb remains 0.7, 0.4, and 0.4 points above the reported results of NovaCov, so the offline gains are not an artifact of the readout.

\begin{table}[t]
\centering
\caption{Offline results with ReKV retrieval ($K=50$, LLaVA-OV-7B). NovaCov results are taken from~\cite{novacov}.}
\label{tab:offline}
\small
\begin{tabular}{@{}lccc@{}}
\toprule
Method & EgoSchema & MLVU & VideoMME\\
\midrule
NovaCov & 61.4 & 67.9 & 57.5\\
Ebb & 62.1 & 68.3 & 57.9\\
\midrule
Gain & +0.7 & +0.4 & +0.4\\
\bottomrule
\end{tabular}
\end{table}

\subsection{Conditioning on Global tokens}

\cref{tab:cond} removes the conditioning on Global tokens: the selector starts from a zero base with covariance $H^{-1}$, while the Global tokens and the Fine count delivered to the language model are unchanged. The drop is larger on StreamingBench, consistent with Global tokens steering the Fine budget away from content they already explain.

\begin{table}[t]
\centering
\caption{Effect of conditioning on Global tokens ($K=50$).}
\label{tab:cond}
\small
\begin{tabular}{@{}lcc@{}}
\toprule
Variant & OVO-Bench & StreamingBench\\
\midrule
Ebb & 53.7 & 69.8\\
w/o conditioning on Global & 53.1 & 68.6\\
\midrule
Drop & $-0.6$ & $-1.2$\\
\bottomrule
\end{tabular}
\end{table}

\subsection{Event segmentation}

\cref{tab:seg} compares fixed windows with adaptive boundaries. At the same maximum length of 16 frames, adaptive boundaries improve on fixed windows by 1.1 points (53.7 vs.\ 52.6). Among adaptive settings, halving the maximum length or changing $\theta$ by a factor of two changes the score by at most 0.6 points.

\begin{table}[t]
\centering
\caption{Event segmentation on OVO-Bench ($K=50$). Maximum length in frames; thresholds relative to the default $\theta$.}
\label{tab:seg}
\small
\begin{tabular}{@{}lccc@{}}
\toprule
Boundary rule & Max.\ length & Threshold & Overall\\
\midrule
Adaptive (default) & 16 & $\theta$ & 53.69\\
\midrule
Fixed window & 4 & -- & 51.19\\
Fixed window & 8 & -- & 52.93\\
Fixed window & 16 & -- & 52.56\\
Adaptive & 8 & $\theta$ & 53.42\\
Adaptive & 16 & $0.5\theta$ & 53.12\\
Adaptive & 16 & $2\theta$ & 53.49\\
\bottomrule
\end{tabular}
\end{table}

\subsection{Ablation definitions}

\paragraph{Budget unit (Table~3a).} \emph{Global and Fine per frame} builds four regional Global tokens and selects $K-4$ Fine tokens independently in each frame. \emph{Global per event, Fine per frame} keeps the event-level Global tokens and divides the remaining $k=KT-M$ Fine slots as $q_t=\lfloor k/T\rfloor+\mathbf 1[t<k\bmod T]$; it uses the same event graph, residual, and covariance updates as Ebb, but each frame can only receive its quota.

\emph{Novelty quotas} also preallocate the $k$ Fine slots, in proportion to frame novelty. With $\tilde X_{t,i}$ the normalized patch $i$ of frame $t$,
\begin{equation}
a_0=1,\quad a_t=\frac{1}{196}\sum_i\Bigl(1-\max_j\mathrm{clip}(\tilde X_{t,i}^\top\tilde X_{t-1,j},0,1)\Bigr),
\end{equation}
so each frame is compared with all patches of the previous frame. Slots are apportioned by largest remainders with a per-frame cap of 192 (ties by frame order, equal shares if all novelty is zero), so $\sum_tq_t=k$. The selector then fills each quota in chronological order with the residual score of Ebb, and unused slots cannot move to other frames.

\paragraph{Components (Table~3b).} \emph{Global tokens only} delivers only the event Global tokens (four per tail frame). \emph{Fine tokens only} delivers $KT$ original tokens selected with a zero base and the unconditioned covariance. \emph{W/o conditioning on Global} keeps the Global tokens and the Fine count but starts the selector from a zero base with covariance $H^{-1}$. \emph{NovaCov coverage objective} keeps the event Global tokens, candidate pool, Fine count, and readout of Ebb, and greedily maximizes the coverage objective of NovaCov~\cite{novacov} instead of reducing $E$.

\paragraph{Segmentation (\cref{tab:seg}).} Fixed windows close after exactly 4, 8, or 16 frames. Adaptive variants change the maximum length or scale $\theta$ by $1/2$ or $2$, keeping all other rules of \cref{app:impl}.

\subsection{Fine allocation and event lengths}

\begin{figure}[t]
\centering
\includegraphics[width=\linewidth]{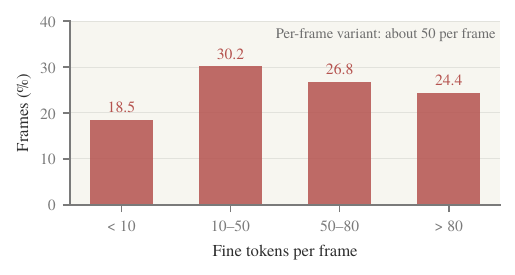}
\caption{Share of frames by the number of Fine tokens under Ebb, over all committed OVO-Bench events. The per-frame variant (Table~3a, second row) gives every frame about 50 Fine tokens.}
\label{fig:alloc}
\end{figure}

\cref{fig:alloc} groups all frames of committed OVO-Bench events by their number of Fine tokens. Under Ebb, 18.5\% of frames receive fewer than 10, 30.2\% receive 10--50, 26.8\% receive 50--80, and 24.4\% receive more than 80, whereas the per-frame variant gives every frame about 50. The event budget thus moves a large share of the Fine tokens away from frames that the Global tokens already explain.

OVO-Bench has 83,799 sampled frames in 9,015 events and StreamingBench 125,306 frames in 13,511 events. On both, events contain 9.3 frames on average (median 7, interquartile range 4--16), and about one third reach the 16-frame cap (33.2\% and 33.4\%).

\subsection{Failure cases}

\begin{figure}[t]
\centering
\setlength{\tabcolsep}{1pt}
\begin{tabular}{ccc}
\includegraphics[width=0.32\linewidth]{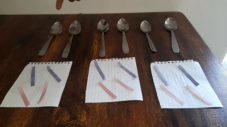}&
\includegraphics[width=0.32\linewidth]{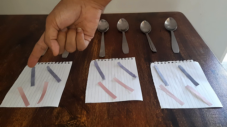}&
\includegraphics[width=0.32\linewidth]{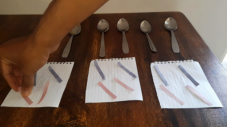}\\[-1pt]
\scriptsize 4\,s\,|\,54 Fine & \scriptsize 16\,s\,|\,70 Fine & \scriptsize 36\,s\,|\,70 Fine\\
\includegraphics[width=0.32\linewidth]{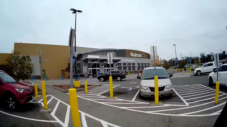}&
\includegraphics[width=0.32\linewidth]{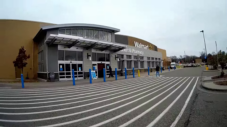}&
\includegraphics[width=0.32\linewidth]{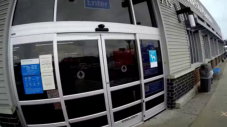}\\[-1pt]
\scriptsize 164\,s\,|\,35 Fine & \scriptsize 176\,s\,|\,56 Fine & \scriptsize 188\,s\,|\,28 Fine\\
\end{tabular}
\caption{Frames from two incorrect answers of Ebb. Top: counting strips on sheets. Bottom: locating the tissue paper. Labels give the timestamp and the number of Fine tokens.}
\label{fig:fail}
\end{figure}

\cref{fig:fail} shows two incorrect answers of Ebb on OVO-Bench.

\emph{Counting fine detail.} At 38.8\,s in \texttt{AutoEvalMetaData/270.mp4}, the question asks which sheet has fewer strips. The answer is ``First on the left'', and Ebb answers ``Third from the left''. The frames shown receive 54, 70, and 70 Fine tokens, above the quota. In the later frames, a hand moves over the leftmost sheet and partly covers its strips, and the answer requires comparing thin, similar strips across sheets.

\emph{Confusing a nearby location.} At 196\,s in an Ego4D clip, the question asks where the tissue paper is. The answer is ``beside the trashcan'', and Ebb answers ``next to the door''. The frames at 164, 176, and 188\,s receive 35, 56, and 28 Fine tokens. The last frame, at the store entrance, shows the trash can at its right edge but receives the fewest Fine tokens of the three, and the door dominates its content. Both cases concern spatial detail within single frames, the task type on which Ebb is below NovaCov (\cref{tab:ovo}).

\section{NovaCov Reimplementation}
\label{app:novacov}

\paragraph{Configuration.} We reimplement NovaCov~\cite{novacov} with the parameters in \cref{tab:novacov}, in the same ReKV pipeline, backbone, preprocessing, prompts, decoding, and scoring as Ebb (\cref{app:impl}). Selection is causal and question-independent; the reference bank is used only by the selector and adds no tokens to the language model. For the low budgets, the number of kept tokens per frame and the ReKV block width are set to $K\in\{24,32\}$, and all other settings are unchanged.

\begin{table}[t]
\centering
\caption{NovaCov reimplementation parameters.}
\label{tab:novacov}
\small
\begin{tabular}{@{}ll@{}}
\toprule
Parameter & Value\\
\midrule
Kept tokens per frame & 50 (24, 32 in Fig.~1c)\\
Reference-bank capacity & 512\\
Half-life & 16 frames\\
Bank matching threshold & 0.9\\
Matched-entry EMA & 0.1\\
Current / residual coverage weights & 0.1 / 0.9\\
Novelty floor & 0.2\\
ReKV block width & $K$ (196 uncompressed)\\
ReKV local tokens / top-$k$ / cached & 15,000 / 64 / 128\\
\bottomrule
\end{tabular}
\end{table}

\paragraph{Reported and reproduced values.} Our reimplementation reaches 52.5 on OVO-Bench, compared with the reported 52.7. Table~1 uses the reported values, and the controlled comparisons use our reimplementation, marked $^\ddagger$. \cref{tab:novacov_vals} lists all NovaCov values used in the paper.

\begin{table}[t]
\centering
\caption{NovaCov values used in the paper.}
\label{tab:novacov_vals}
\small
\setlength{\tabcolsep}{4pt}
\begin{tabular}{@{}llcc@{}}
\toprule
Setting & Source & OVO & SB\\
\midrule
LLaVA-OV, $K=50$ & reported & 52.7 & 68.4\\
LLaVA-OV, $K=50$, ReKV retr. & ours & 52.5 & --\\
LLaVA-OV, $K=50$, Event retr. & ours & 53.0 & --\\
LLaVA-OV, $K=50$, Recent & ours & 52.6 & --\\
LLaVA-OV, $K=32$ & ours & 51.4 & --\\
LLaVA-OV, $K=24$ & ours & 50.1 & --\\
LLaVA-Video, $K=50$ & ours & 49.8 & 70.7\\
\bottomrule
\end{tabular}
\end{table}

\paragraph{Readouts.} With ReKV retrieval, NovaCov uses its original setting: block width 50, 15,000 local tokens, 64 retrieved blocks, and 128 cached blocks; uncompressed ReKV uses 196-token blocks. Event retrieval and Recent use the 3,200-token budget of \cref{app:tail}, with compression, sampling, and the reference bank unchanged.

\paragraph{StreamingTOM.} We use only the compression module of StreamingTOM~\cite{streamingtom} at 50 tokens per frame, so that it shares the ReKV memory and retrieval with the other methods.

\section{Conditional Token Demand}
\label{app:demand}

\paragraph{Definition.} For frame $t$ in event $e$, let $F_t=\{f_{ti}\}_{i=1}^N$ be its L2-normalized post-projector features ($N=196$ on the $14\times14$ grid). Let $\delta(u,v)=\max\{0,1-\mathrm{clip}(u^\top v,-1,1)\}$, and let $\mathcal N(i)$ be the valid $3\times3$ neighborhood of position $i$, without wraparound. The initial residual of position $i$ is
\begin{equation}
r_i^{(0)}=\min\Bigl\{1,\min_{s\in e,\,s<t}\ \min_{j\in\mathcal N(i)}\delta(f_{ti},f_{sj})\Bigr\},
\end{equation}
with $r_i^{(0)}=1$ for the first frame. The references are the original features of the earlier frames, not the tokens kept by any compression method. Starting from $S=\emptyset$, tokens of frame $t$ are added greedily: with $r_i(S)=\min\{r_i^{(0)},\min_{j\in S}\delta(f_{ti},f_{tj})\}$, each step adds
\begin{equation}
j^\star\in\argmax_{j\notin S}\sum_{i=1}^N\max\{r_i(S)-\delta(f_{ti},f_{tj}),0\},
\end{equation}
with ties broken by the smallest index. The demand $d_t(\epsilon)=|S|$ is the size of the first set with $N^{-1}\sum_ir_i(S)\le\epsilon$, and is zero if the initial residual already satisfies the tolerance. The three tolerances are first crossings of the same greedy sequence. The measure uses neither the $H$-norm, the Global tokens, nor the selector of Ebb. It is the demand under this fixed greedy rule, not the smallest covering set or a guarantee for answering questions.

\paragraph{Surplus and shortfall.} Under a per-frame quota $K$, frame $t$ is in surplus if $d_t(\epsilon)<K$ and in shortfall if $d_t(\epsilon)>K$. We use the online event boundaries of Ebb and exclude the first frame of each event, leaving 74,784 frames in 8,937 events on OVO-Bench and 111,795 frames in 13,466 events on StreamingBench. Frame statistics weight frames equally; an event counts as containing both kinds if it has at least one frame on each side of $K$.

\paragraph{Sensitivity.} \cref{tab:demand} reports, at $K=50$, the average demand and the share of events containing both kinds of frames for three tolerances. At $\epsilon=0.10$, the average demand (36.6 on OVO-Bench, 32.1 on StreamingBench) is well below the quota, yet 36.7\% and 30.5\% of the frames demand more than 50: the per-frame budget has slack on average and still leaves individual frames short. A looser tolerance ($\epsilon=0.20$) puts almost every frame in surplus, and a tighter one ($\epsilon=0.05$) puts most frames in shortfall, so the share of events with both kinds falls in both directions. Changing $\epsilon$ thus has the same effect as moving the quota relative to the demand. The 65\% and 60\% in Sec.~1 are findings at $\epsilon=0.10$; the case for event budgets rests on the accuracy results and the same-budget ablations in Table~3a.

\begin{table}[t]
\centering
\caption{Conditional token demand at $K=50$ (first frame of each event excluded).}
\label{tab:demand}
\small
\begin{tabular}{@{}ccccc@{}}
\toprule
& \multicolumn{2}{c}{Avg.\ demand} & \multicolumn{2}{c}{Events with both}\\
\cmidrule(lr){2-3}\cmidrule(l){4-5}
$\epsilon$ & OVO & SB & OVO & SB\\
\midrule
0.05 & 80.6 & 72.7 & 32.3\% & 34.5\%\\
0.10 & 36.6 & 32.1 & 64.7\% & 60.2\%\\
0.20 & 3.7 & 3.2 & 0.0\% & 0.04\%\\
\bottomrule
\end{tabular}
\end{table}

\section{Benchmarks and Backbones}
\label{app:bench}

\paragraph{OVO-Bench.} OVO-Bench~\cite{ovobench} evaluates online video understanding: each question is asked at a timestamp, and the model may use only the frames before it. Its 12 tasks form three categories. Real-Time Visual Perception asks about what is visible around the question time: optical character recognition (OCR), action recognition (ACR), attribute recognition (ATR), spatial understanding (STU), future prediction (FPD), and object recognition (OJR). Backward Tracing asks about earlier content: episodic memory (EPM), action sequence identification (ASI), and hallucination detection (HLD). Forward Active Responding queries the model at several later timestamps and asks whether the evidence needed for the answer has appeared: repetition event count (REC), sequential steps recognition (SSR), and clues reveal responding (CRR). We use the evaluation set of NovaCov~\cite{novacov}, with 644 videos and 3,035 questions; \cref{tab:ovo} lists the questions per task.

\paragraph{StreamingBench.} We use the ten Real-Time Visual Understanding tasks of StreamingBench~\cite{streamingbench}: clips summarization (CS), object perception (OP), attribute perception (ATP), prospective reasoning (PR), action perception (ACP), spatial understanding (SU), event understanding (EU), counting (CT), text-rich understanding (TR), and causal reasoning (CR). Each question is again posed at a timestamp of the stream. We use the evaluation set of NovaCov~\cite{novacov}, with 498 videos and 2,495 questions.

\paragraph{Offline benchmarks.} EgoSchema~\cite{egoschema} asks multiple-choice questions about three-minute egocentric clips from Ego4D that require reasoning over long activities; we report the full test set of 5,031 questions, scored by the official server. MLVU~\cite{mlvu} contains videos from about three minutes to two hours with multiple-choice tasks such as topic reasoning, anomaly recognition, needle question answering, action order, and action counting; we report multiple-choice accuracy on its dev set. VideoMME~\cite{videomme} contains 900 videos from six domains with 2,700 questions, split into short, medium, and long videos; we evaluate without subtitles. On these benchmarks, the video is streamed through the same pipeline at 0.5\,fps before the question is asked, and Ebb reads question-relevant events (\cref{app:tail}).

\paragraph{Backbones.} LLaVA-OneVision-7B~\cite{llavaov} combines a SigLIP vision encoder with the Qwen2-7B language model; for video, each frame is pooled to a $14\times14$ grid of 196 tokens (\cref{tab:config}). LLaVA-Video-7B~\cite{llavavideo} has the same architecture, is initialized from LLaVA-OneVision, and is trained on the LLaVA-Video-178K video instruction data. It also represents each frame by 196 tokens on a $14\times14$ grid. On both backbones, Ebb keeps $K=50$ tokens per frame on average and uses all other settings in \cref{tab:config}.